\documentclass[letterpaper]{article} 
\usepackage{aaai2027}  
\nocopyright
\usepackage[hyphens]{url}  
\usepackage{graphicx} 
\usepackage{natbib}  
\usepackage{caption} 
\usepackage{algorithm}
\usepackage{algorithmic}

\usepackage{comment}

\usepackage{newfloat}
\usepackage{listings}
\DeclareCaptionStyle{ruled}{labelfont=normalfont,labelsep=colon,strut=off} 
\floatstyle{ruled}
\newfloat{listing}{tb}{lst}{}
\floatname{listing}{Listing}

\usepackage[table]{xcolor}
\usepackage{array}
\usepackage{booktabs}

\newcolumntype{L}[1]{>{\raggedright\arraybackslash}p{#1}}
\newcolumntype{C}[1]{>{\centering\arraybackslash}p{#1}}

\newcommand{\benchYes}{\textcolor{green!50!black}{\ensuremath{\surd}}}
\newcommand{\benchPart}{\textcolor{orange!85!black}{\ensuremath{\triangle}}}
\newcommand{\benchNo}{\textcolor{red!70!black}{\ensuremath{\times}}}
\newcommand{\benchNR}{\textcolor{gray}{\textsc{NR}}}

\newcommand{\inc}[3]{#1/\textbf{#2}\,
  \textcolor{green!45!black}{\ensuremath{\uparrow\!#3}}}
\newcommand{\dec}[3]{#1/\textbf{#2}\,
  \textcolor{red!70!black}{\ensuremath{\downarrow\!#3}}}
\newcommand{\same}[2]{#1/\textbf{#2}\,
  \textcolor{gray}{\ensuremath{\rightarrow\!0}}}
\newcommand{\na}{\textcolor{gray}{--}}

\newcommand{\high}[1]{\cellcolor{blue!10}#1}
\newcommand{\vhigh}[1]{\cellcolor{blue!22}#1}

\definecolor{itsblue}{HTML}{1F77B4}
\definecolor{itmgreen}{HTML}{2CA02C}
\definecolor{itlpurple}{HTML}{9467BD}
\definecolor{rsorange}{HTML}{FF7F0E}
\definecolor{rmred}{HTML}{D62728}
\definecolor{rlcyan}{HTML}{17BECF}

\title{HighSchoolBench: Is Your Multimodal LLM Smarter Than a High Schooler?}
\author{
    Krishna Rani\textsuperscript{\rm 1},
    Jennifer D'Souza\textsuperscript{\rm 2,3}
}
\affiliations{
    \textsuperscript{\rm 1}Leibniz University Hannover, Hannover, Germany\\
    \textsuperscript{\rm 2}TIB Leibniz Information Centre for Science and Technology, Hannover, Germany\\
    \textsuperscript{\rm 3}Tallinn University of Technology, Tallinn, Estonia\\
    krishna.rani@stud.uni-hannover.de, jennifer.dsouza@tib.eu
}

\begin{document}

\maketitle

\begin{abstract}
We introduce HighSchoolBench, a multimodal benchmark of 9,856 authentic multiple-choice and open-ended questions from 24 Grades 9--12 assessments and competitions across 11 subjects. It preserves required passages, equations, diagrams, charts, maps, and tables; 30.0\% are open-ended and 26.7\% require images. A reusable pipeline combines optical character recognition, source-specific preprocessing, large language model-based information extraction, and human validation. We evaluate 22 instruction-tuned and reasoning language and vision-language models in zero- and few-shot settings. Reasoning models lead on multiple-choice questions, but open-ended, image-based, and worked-solution tasks remain difficult, with inconsistent few-shot gains.
\end{abstract}


\section{Introduction}

\begin{figure*}[!htb]
\centering
\includegraphics{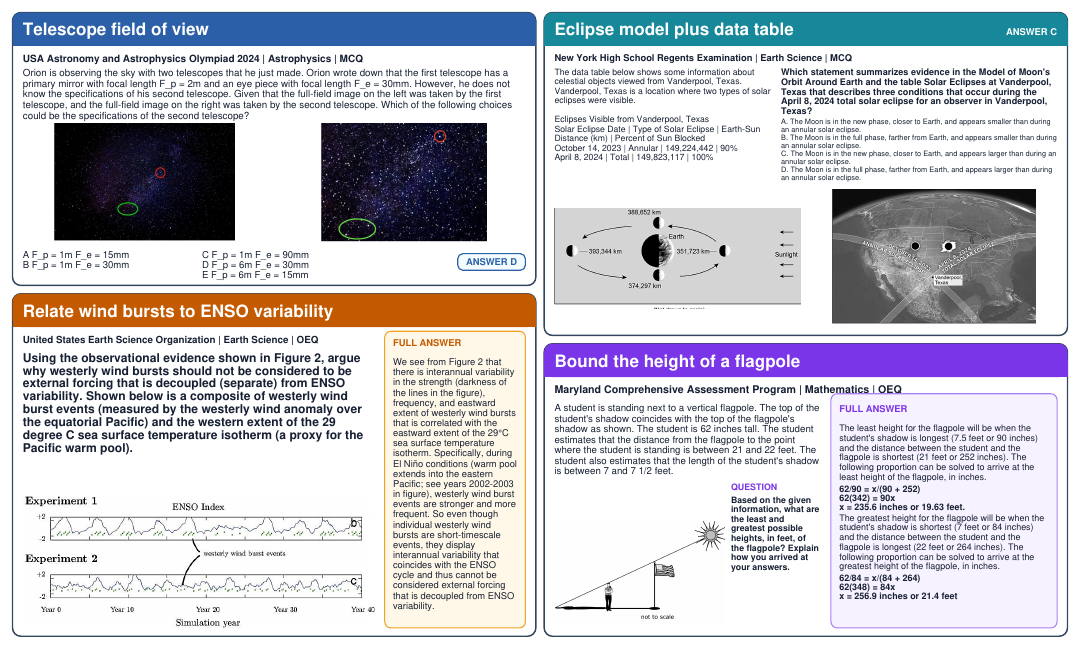}
\caption{Representative HighSchoolBench examples spanning multiple subjects, assessment sources, and multimodal layouts. The OEQs require an explanatory response (bottom left) and a worked solution (bottom right).}
\label{fig:examples-HighSchoolBench}
\end{figure*}

Generative AI is increasingly explored in educational applications, including tutoring and personalized learner support \cite{kasneci2023chatgpt,zhang2024systematic}, as well as feedback and assessment \cite{yan2024practical}. Reliable use in these settings requires evaluation against the knowledge, skills, and task formats expected at particular educational stages. Existing benchmarks capture complementary dimensions---school-level reasoning, broad disciplinary coverage, authentic examination provenance, or multimodality---but rarely combine them within a bounded upper-secondary setting. We therefore introduce \textbf{HighSchoolBench}, comprising 9,856 questions from 24 publicly released U.S.-based national, international, and state assessments and academic competitions for Grades 9--12. It combines multiple-choice questions (MCQs) with nearly 30\% open-ended questions (OEQs) while preserving the passages, equations, diagrams, charts, maps, illustrations, and tables required to answer them. Figure~\ref{fig:examples-HighSchoolBench} presents representative examples.

For educational applications, the central question is \textit{whether a model performs reliably at the level and on the task formats expected of a defined learner population.} This stage-grounded evaluation is particularly important because performance can deteriorate under compositional complexity and minor problem variations \cite{dziri2023faith,mirzadeh2025gsm,shojaee2026illusion}, while intrinsic self-correction and generated explanations may also be unreliable \cite{turpin2023unfaithful,huang2024selfcorrect}. Yet upper-secondary evaluation remains fragmented: EXAMS-V is restricted to MCQs \cite{exams-v}; OlympiadBench concentrates on advanced mathematics and physics competitions \cite{olympiadbench}; and MDK12-Bench spans the full K--12 range without isolating Grades 9--12 \cite{mdk12}. HighSchoolBench fills the resulting gap between authentic examination benchmarking and multidisciplinary, multimodal, mixed-format evaluation, enabling deployment-relevant assessment for the learners and tasks educational applications are intended to support.

Our contributions are twofold. \textbf{(1)} We construct HighSchoolBench using a reusable OCR-centered pipeline that converts heterogeneous examination PDFs into validated, structured records through multimodal parsing, source-specific preprocessing, LLM-based information extraction (IE), and human validation. It handles formats from Advanced Placement (AP) and International Baccalaureate (IB) materials with separate scoring guides to state examinations and folder-based Olympiad archives. The benchmark contains 9,856 MCQs and OEQs from 24 sources across 11 subjects, with subdomains from electrochemistry and bonding to cosmology and macroeconomics. Its metadata supports evaluation by grade, subject, domain, subdomain, source, assessment type, question and answer format, and modality. To our knowledge, it is the first Grades 9--12 benchmark to combine such diverse authentic examination formats, disciplinary coverage, multimodal context, and OEQs. \textbf{(2)} We evaluate 22 LLMs and VLMs across small, mid-sized, and large instruction-tuned and reasoning variants. \textit{Our goal is not to propose a new model, but to provide a standardized resource for evaluating models intended for high-school educational applications.} We examine the effects of scale, tuning, and few-shot prompting, along with challenges across modalities, OEQ forms, and domains. 

To support the research community in advancing AI for education, we publicly release the two datasets produced in this work, \url{https://huggingface.co/datasets/SciKnowOrg/HighSchoolBench-MCQ} and \url{https://huggingface.co/datasets/SciKnowOrg/HighSchoolBench-OEQ}, on Hugging Face. We also provide dedicated public leaderboards for \url{https://huggingface.co/spaces/SciKnowOrg/HighSchoolBench-MCQ-Leaderboard} and \url{https://huggingface.co/spaces/SciKnowOrg/HighSchoolBench-OEQ-Leaderboard} to facilitate reproducible evaluation, systematic model comparison, and tracking of progress in high-school-level reasoning across disciplines and modalities. We next situate these contributions among broad capability, school-oriented, and examination-based benchmarks. 

\section{Related Work}

\begin{table*}[!htb]
\centering
\scriptsize
\setlength{\tabcolsep}{2.0pt}
\renewcommand{\arraystretch}{1.04}

\caption{Comparison of representative academic and examination-based benchmarks by coverage, nominal level, educational setting, question representation, and benchmark construction. Benchmarks are grouped by their principal evaluation setting.}
\label{tab:benchmark-feature-matrix}

\begin{tabular}{@{}
L{0.220\textwidth}
L{0.082\textwidth}
L{0.100\textwidth}
C{0.048\textwidth}
C{0.038\textwidth}
C{0.028\textwidth}
C{0.070\textwidth}
C{0.038\textwidth}
C{0.038\textwidth}
C{0.032\textwidth}
C{0.032\textwidth}
C{0.064\textwidth}
C{0.075\textwidth}
@{}}

\toprule

\textbf{Benchmark}
& \multicolumn{3}{c}{\textbf{Coverage}}
& \multicolumn{3}{c}{\textbf{Educational Setting}}
& \multicolumn{4}{c}{\textbf{Question Representation}}
& \multicolumn{2}{c}{\textbf{Benchmark Construction}} \\

\cmidrule(lr){2-4}
\cmidrule(lr){5-7}
\cmidrule(lr){8-11}
\cmidrule(l){12-13}

& \multicolumn{1}{c}{\textbf{Domain}}
& \multicolumn{1}{c}{\textbf{Level}}
& \textbf{Scale}
& \textbf{School}
& \textbf{HS}
& \textbf{Auth. Test}
& \textbf{MCQ}
& \textbf{OEQ}
& \textbf{Fig.}
& \textbf{Tab.}
& \textbf{Raw Docs.}
& \textbf{Automation} \\

\midrule

\rowcolor{black!6}
\multicolumn{13}{@{}l}{%
  \strut\itshape Broad and robustness-oriented benchmarks
} \\

\mbox{MMLU-Pro~\citep{mmlu-pro}}
& Broad acad.
& Adv. acad.
& 12,032
& \benchNo
& \benchNo
& \benchPart
& \benchYes
& \benchNo
& \benchNo
& \benchNo
& \benchNo
& \benchYes \\

\mbox{MMLU-CF~\citep{mmlu-cf}}
& Broad acad.
& Mixed acad.
& 20,000
& \benchNo
& \benchNo
& \benchNR
& \benchYes
& \benchNo
& \benchNo
& \benchNR
& \benchYes
& \benchYes \\

\mbox{LiveBench~\citep{livebench}}
& Multi.
& Adv. mixed
& 1,000
& \benchPart
& \benchPart
& \benchPart
& \benchPart
& \benchYes
& \benchNR
& \benchYes
& \benchYes
& \benchYes \\

\midrule

\rowcolor{black!6}
\multicolumn{13}{@{}l}{%
  \strut\itshape School-, examination-, and education-oriented benchmarks
} \\

\mbox{QASC~\citep{qasc}}
& Science
& Elem.--middle
& 9,980
& \benchYes
& \benchNo
& \benchNo
& \benchYes
& \benchNo
& \benchNo
& \benchNo
& \benchNo
& \benchPart \\

\mbox{ARC-DA~\citep{arc-da}}
& Science
& Grades 3--9
& 2,985
& \benchYes
& \benchNR
& \benchPart
& \benchPart
& \benchYes
& \benchNR
& \benchNR
& \benchNo
& \benchNo \\

\mbox{GSM8K~\citep{gsm8k}}
& Math
& Grade school
& 8.5K
& \benchYes
& \benchNo
& \benchNo
& \benchNo
& \benchYes
& \benchNR
& \benchNR
& \benchNo
& \benchNo \\

\mbox{MATH~\citep{MATH}}
& Math
& HS comp.
& 12,500
& \benchYes
& \benchYes
& \benchYes
& \benchPart
& \benchYes
& \benchYes
& \benchNR
& \benchYes
& \benchNo \\

\mbox{ScienceQA~\citep{scienceqa}}
& Science
& Grades 1--12
& 21,208
& \benchYes
& \benchPart
& \benchNo
& \benchYes
& \benchPart
& \benchYes
& \benchPart
& \benchYes
& \benchYes \\

\mbox{EXAMS-V~\citep{exams-v}}
& Multi.
& Grades 4--12
& 20,932
& \benchYes
& \benchYes
& \benchYes
& \benchYes
& \benchNo
& \benchYes
& \benchYes
& \benchYes
& \benchPart \\

\mbox{AGIEval~\citep{agieval}}
& Multi.
& HS--grad./prof.
& 8,062
& \benchPart
& \benchPart
& \benchYes
& \benchYes
& \benchPart
& \benchNo
& \benchNR
& \benchPart
& \benchNo \\

\mbox{OlympiadBench~\citep{olympiadbench}}
& Math; physics
& CEE--comp.
& 8,476
& \benchYes
& \benchYes
& \benchYes
& \benchPart
& \benchYes
& \benchYes
& \benchPart
& \benchYes
& \benchYes \\

\mbox{HiPhO~\citep{yu2025hipho}}
& Physics
& HS olymp.
& 360
& \benchYes
& \benchYes
& \benchYes
& \benchPart
& \benchYes
& \benchYes
& \benchPart
& \benchYes
& \benchYes \\

\mbox{MDK12-Bench~\citep{mdk12}}
& STEM-dom.
& K--12
& 141,320
& \benchYes
& \benchPart
& \benchYes
& \benchYes
& \benchYes
& \benchYes
& \benchNR
& \benchPart
& \benchYes \\

\mbox{EduBench~\citep{edubench}}
& Education
& K--12 to grad.
& 18,821
& \benchPart
& \benchPart
& \benchNo
& \benchPart
& \benchYes
& \benchNR
& \benchNR
& \benchNo
& \benchYes \\

\midrule

\rowcolor{black!6}
\multicolumn{13}{@{}l}{%
  \strut\itshape Graduate- and expert-level benchmarks
} \\

\mbox{GPQA~\citep{gpqa}}
& Expert sci.
& Graduate
& 448
& \benchNo
& \benchNo
& \benchNo
& \benchYes
& \benchNo
& \benchNR
& \benchNR
& \benchNo
& \benchNo \\

\mbox{HLE~\citep{hle}}
& Multi.
& Expert
& 2,500
& \benchNo
& \benchNo
& \benchNo
& \benchYes
& \benchYes
& \benchYes
& \benchNR
& \benchNo
& \benchNo \\

\midrule

\rowcolor{black!6}
\multicolumn{13}{@{}l}{%
  \strut\itshape Proposed benchmark
} \\

\textbf{HighSchoolBench}
& \shortstack[l]{\textbf{Multi.;}\\\textbf{STEM-dom.}}
& \shortstack[l]{\textbf{Grades 9--12;}\\\textbf{broad HS--comp.}}
& \textbf{9,856}
& \benchYes
& \benchYes
& \benchYes
& \benchYes
& \benchYes
& \benchYes
& \benchYes
& \benchYes
& \benchYes \\

\bottomrule
\end{tabular}

\vspace{2pt}
\parbox{0.99\textwidth}{%
\scriptsize
\emph{Note:}
School denotes school-level content, HS an explicit high-school or upper-secondary focus, and Auth. Test authentic administered assessment materials such as examinations, standardized assessments, or competitions. Fig. includes figures, diagrams, graphs, and maps; Tab. denotes tabular context. Raw Docs. indicates construction from original source documents. \benchYes{} denotes explicit support, \benchPart{} limited or mixed support, \benchNo{} explicit absence, and \benchNR{} information not reported or not verifiable. Scale denotes the total number of benchmark instances described by the cited paper. 
MDK12-Bench is marked as partial under Raw Docs. because the paper reports collection from open-access exam repositories but does not explicitly describe reconstruction from original examination documents. Multi. = multidisciplinary, acad. = academic, STEM-dom. = STEM-dominant, and elem. = elementary. Level denotes the nominal educational, examination, or competition level represented in each benchmark rather than a normalized empirical difficulty score. CEE = college entrance examination; comp. = competition; olymp. = olympiad; K--12 = kindergarten through Grade 12; grad. = graduate level; prof. = professional qualification level. 
}

\end{table*}

As summarized in Table~\ref{tab:benchmark-feature-matrix}, existing benchmarks address complementary parts of this evaluation setting. Broad capability benchmarks such as MMLU-Pro~\cite{mmlu-pro}, MMLU-CF~\cite{mmlu-cf}, and LiveBench~\cite{livebench} emphasize harder reasoning, contamination control, or continual updating, while GPQA~\cite{gpqa} and Humanity's Last Exam~\cite{hle} target graduate- or expert-level questions; none is organized around authentic secondary-school assessment. School-oriented benchmarks provide a closer level match but remain narrower: QASC~\cite{qasc} and ARC-DA~\cite{arc-da} focus on elementary- and middle-school science, ScienceQA~\cite{scienceqa} spans grades~1--12 but is concentrated below high school, and GSM8K~\cite{gsm8k} and MATH~\cite{MATH} cover grade-school arithmetic and advanced mathematics competitions, respectively. Examination-based benchmarks better preserve assessment provenance, yet AGIEval~\cite{agieval} spans levels from high-school competitions to professional examinations, OlympiadBench~\cite{olympiadbench} and HiPhO~\cite{yu2025hipho} focus on advanced mathematics and physics, EXAMS-V~\cite{exams-v} spans grades~4--12 but includes only MCQs, MDK12-Bench~\cite{mdk12} covers the full K--12 range, and EduBench~\cite{edubench} evaluates synthetic educational scenarios rather than official tests.

HighSchoolBench is currently English-language, while multilingual educational evaluation is represented by MMSciBench~\cite{mmscibench}, MEENA~\cite{meena}, VMLU~\cite{vmlu}, ViPPS~\cite{vipps}, reVISION~\cite{revision}, Kaleidoscope~\cite{kaleidoscope}, EuraGovExam~\cite{euragovexam}, and PISA-Bench~\cite{pisa-bench}. Extending HighSchoolBench in this direction would require alignment with differing curricula, grade structures, examination practices, and culturally specific knowledge rather than direct translation alone. Against this landscape, HighSchoolBench contributes 9,856 authentic Grades~9--12 questions with multidisciplinary, STEM-dominant coverage, both MCQs and OEQs, preserved multimodal context, and document-level construction from heterogeneous source PDFs. These characteristics jointly distinguish HighSchoolBench from existing benchmarks and motivate the construction described next.

\section{Our Approach: Building HighSchoolBench}

HighSchoolBench contains 9,856 MCQs and OEQs from 24 official Grades~9--12 assessments and competitions. It preserves the passages, equations, diagrams, charts, maps, illustrations, and tables required to answer questions that cannot be interpreted from text alone. Of these, 7,279 come from 12 national or international assessments and academic competitions, including the National Assessment of Educational Progress (NAEP), SAT, Preliminary SAT (PSAT), Advanced Placement (AP), International Baccalaureate (IB), and the U.S. Chemistry, Physics, Biology, and Astronomy and Astrophysics Olympiads. The remaining 2,577 come from 12 state programmes, including the Massachusetts Comprehensive Assessment System, New York Regents Examinations, Pennsylvania Keystone Exams, State of Texas Assessments of Academic Readiness, Virginia Standards of Learning, and state assessments from Florida, Georgia, Maryland, and Michigan; source-level descriptions and counts are provided in the supplementary material.

\begin{figure}[!htb]
\centering
\includegraphics[width=\columnwidth]{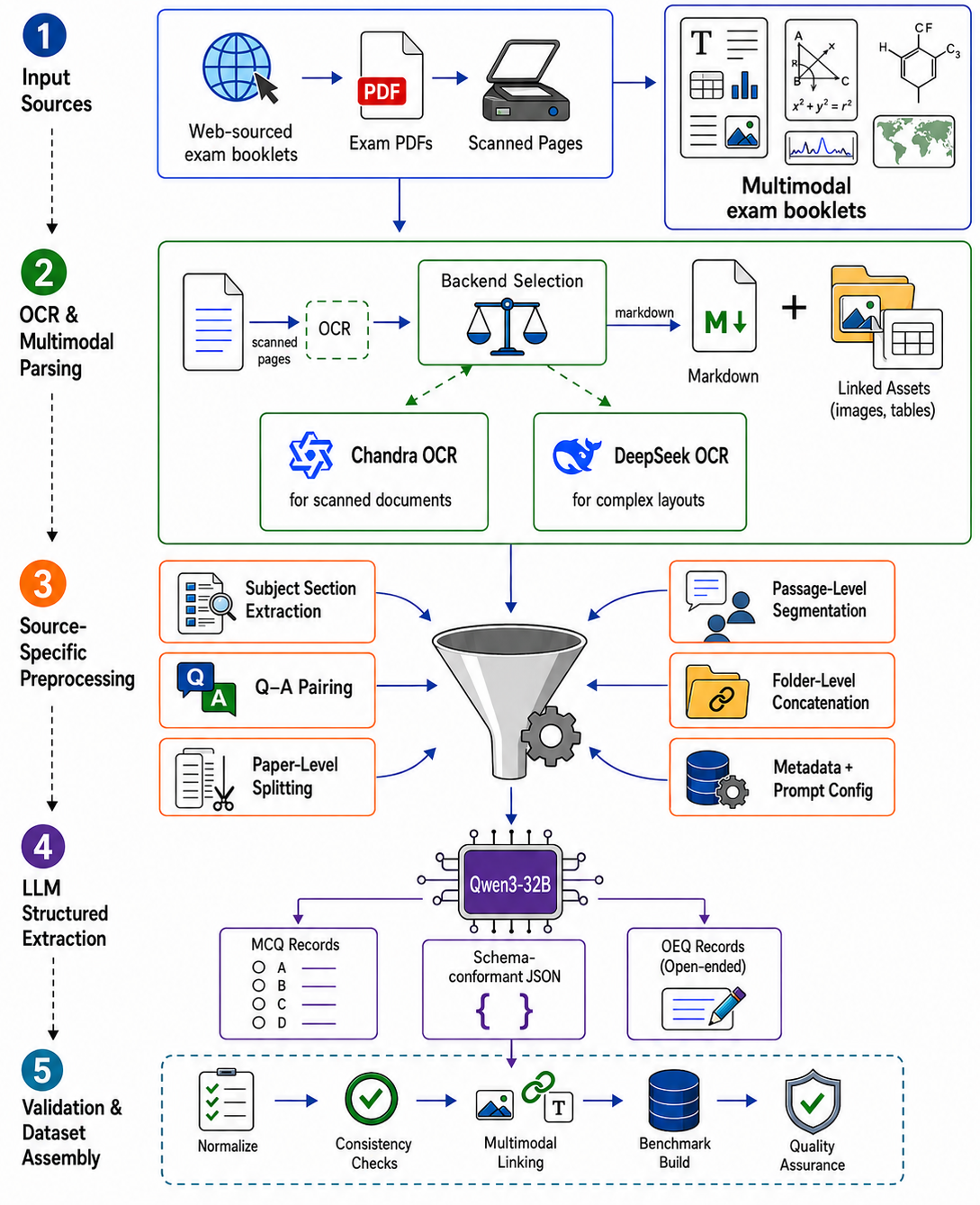}
\caption{HighSchoolBench construction workflow, from web-sourced multimodal exam booklets to validated multiple-choice and open-ended benchmark records.}
\label{fig:workflow-HighSchoolBench}
\end{figure}

Constructing HighSchoolBench at scale required a precise OCR-centered framework for varied and complex examination layouts. Developing this reusable workflow is our first contribution. As shown in Figure~\ref{fig:workflow-HighSchoolBench}, it transforms heterogeneous web-sourced examination booklets into structured benchmark records through OCR-based document parsing, source-specific preprocessing, LLM-based IE, validation, and dataset assembly. The remainder of this section details each stage of the workflow.

\noindent{\textbf{Task definition.}} First, we formalize structured data instances that are the extraction target. Given a raw examination document \(D\), the extraction task produces \(\mathcal{E}(D)=\{x_i\}_{i=1}^{N_D}\), where each JSON record is \(x_i=(m_i,\tau_i,q_i,C_i,Y_i)\). Here, \(m_i\) denotes source metadata, \(\tau_i\in\{\mathrm{MCQ},\mathrm{OEQ}\}\) the question type, \(q_i\) the student-facing question, \(C_i\) its required context, and \(Y_i\) the answer information. Let \(T\), \(I\), and \(B\) denote textual, image, and tabular context, and let the superscript \(c\) indicate multiple images or tables with element-specific captions or descriptions. For MCQs, \(C_i\in\mathcal{C}_{M}=\{T,T+I,T+B,T+B+I,T+I^{c},T+B^{c}, T+B^{c}+I^{c}\}\). Their answer structure is \(Y_i=(O_i,u_i,A_i)\), where \(O_i=\{o_{ij}\}_{j=1}^{n_i}\) is a variable-length option set, \(u_i\in\{T,I,B\}\) is the option modality, and \(A_i\subseteq\{1,\ldots,n_i\}\) contains the correct option indices. An MCQ is single-answer if \(|A_i|=1\) and multiple-answer otherwise. By contrast, OEQs require answers to be constructed rather than selected from fixed options. Their supported context configurations are \(C_i\in\mathcal{C}_{O}=\{T,I,B,B+I,T+I^{c}\}\), and their answer structure is \(Y_i=(R_i,g_i)\). Here, \(R_i\) contains the available reference answer, rubric, scoring guide, or markscheme, while \(g_i\in\{\mathrm{W},\mathrm{E},\mathrm{M},\mathrm{S}\}\) denotes a worked solution, description or explanation, multi-part answer, or exact short answer.

\noindent{\textbf{Stage 1: OCR and Multimodal Document Parsing.}} The first stage converts digital PDFs and scanned examination booklets into a common intermediate representation. Optical character recognition (OCR) recovers text while preserving reading order, question numbering, answer options, tables, section boundaries, and references to visual elements. We use OCR rather than direct end-to-end VLM processing because many sources span multiple pages and require stable reconstruction before question extraction. This yields an inspectable, reusable representation for preprocessing and validation, making it easier to distinguish OCR errors from later extraction errors.

We used Chandra OCR \cite{datalab2026chandra} and DeepSeek OCR \cite{wei2025deepseek,wei2026deepseek} as complementary backends. Chandra OCR was used primarily for scanned documents, whereas DeepSeek OCR was preferred for digital or complex layouts containing dense tables, equations, figures, or irregular reading order. Because OCR precedes question segmentation, we selected a backend for each coherent source group through pilot comparisons of reading order, notation, table recovery, and image placement. The output comprised Markdown with linked visual assets, as shown in Stage~1 of Figure~\ref{fig:workflow-HighSchoolBench}; images were stored separately near their original positions, while tables retained as Markdown or HTML.

\noindent{\textbf{Stage 2: Source-Specific Preprocessing.}} Assessment materials vary widely, including single- and multi-subject booklets, separate answer keys, scoring guides, markschemes, and folder-based competition archives. We identified six recurring preprocessing patterns: (1) cleanup and pass-through for documents already organized near the question level; (2) extraction of relevant subject sections from multi-subject booklets; (3) pairing question papers with separately released answer keys, scoring guides, or markschemes; (4) splitting multi-paper bundles into paper-level units; (5) segmenting shared passages, experiments, tables, graphs, or figures together with their associated questions; and (6) concatenating related competition materials distributed across multiple files. For example, we extracted SAT mathematics sections, paired AP free-response questions with scoring guidelines, separated IB papers and markschemes, grouped New York Regents science passages and figures with their questions, and concatenated Science Bowl or Olympiad files by year or source folder. Each procedure was selected through manual inspection and reused for documents with the same structure.

Source and subject labels were mapped to controlled identifiers for metadata assignment and prompt routing. Configurations could also specify the domain, subdomain, assessment stage, paper level, and question format. Multiple-choice prompts requested the question, required context, options, and official answer; open-ended prompts requested the question, context, and available answer, rubric, markscheme, or scoring information.

\noindent{\textbf{Stage 3: LLM-Based Structured Extraction.}} Stage~3 converts each preprocessed input into standardized JSON records using \texttt{Qwen3-32B} \cite{qwen3-technical-report}. Each prompt contains the document content, source-specific instructions, controlled metadata, and output schema. Following the task definition, each record instantiates \(x_i=(m_i,\tau_i,q_i,C_i,Y_i)\), where \(C_i\) captures the required textual, image, or tabular context and \(Y_i\) represents either multiple-choice or open-ended answer information. The model returns only schema-conformant JSON.

For each item, IE recovers the metadata, question type, student-facing question, required textual, image, and tabular context, and answer information. Context includes passages, equations, statements, tables, graphs, maps, figures, or experiments. For MCQs, the schema records variable-length options, their modality, and one or more correct indices. For OEQs, it records the reference answer, rubric, scoring guide, or markscheme and classifies it as a worked solution, explanation, multi-part answer, or exact short answer. Visual assets remain positionally linked. The model performs IE only, preserves wording, and does not infer missing content. The question paper is authoritative for the question and context, while the answer materials are authoritative for the answer. This yields 6,904 MCQs and 2,952 OEQs, classified by question type, context modality, option modality, and OEQ answer form.

\noindent{\textbf{Stage 4: Validation and Dataset Assembly.}} Stage 4 applies automated checks and human review to verify question--context--answer alignment before assembly; prompts and raw responses are retained for reproducibility and error analysis. The parser supports JSON arrays, JSONL, and streamed JSON objects, with limited recovery of malformed escape sequences. Unparseable outputs are retained for inspection and excluded until corrected and validated. Validated records are consolidated into the final MCQ and OEQ datasets with standardized metadata and links to their visual assets.

\begin{table*}[t]
\centering
\setlength{\tabcolsep}{2pt}
\begin{minipage}[t]{0.25\textwidth}
\centering
\scriptsize
\caption{HighSchoolBench dataset composition.}
\label{tab:hsb_composition}
\begin{tabular}{@{}lr@{}}
\toprule
\rowcolor{blue!10}Statistic & Number \\
\midrule
\rowcolor{red!5}\multicolumn{2}{@{}l@{}}{\textit{Dataset size}} \\
Total questions & 9,856 (100.0\%) \\
MCQs & 6,904 (70.0\%) \\
OEQs & 2,952 (30.0\%) \\
Assessment programs & 24 \\
Subjects & 11 \\
\midrule
\rowcolor{red!5}\multicolumn{2}{@{}l@{}}{\textit{Assessment groups}} \\
Nat./intl./competition & 7,279 (73.9\%) \\
State assessments & 2,577 (26.1\%) \\
\midrule
\rowcolor{red!5}\multicolumn{2}{@{}l@{}}{\textit{Context and answer choices}} \\
Image context & 2,635 (26.7\%) \\
Table context & 722 (7.3\%) \\
Image+table context & 147 (1.5\%) \\
Text choices (MCQ) & 6,661 (96.5\%) \\
Image choices (MCQ) & 223 (3.2\%) \\
Table choices (MCQ) & 20 (0.3\%) \\
\bottomrule
\end{tabular}
\vspace{1pt}
\begin{tabular}{@{}lrlr@{}}
\toprule
\rowcolor{blue!10}\multicolumn{4}{@{}l@{}}{Subject distribution} \\
\midrule
Biol. & 2,002 (20.3\%) & Chem. & 1,993 (20.2\%) \\
Math. & 1,808 (18.3\%) & Phys. & 1,665 (16.9\%) \\
Earth Sci. & 868 (8.8\%) & Astro. & 557 (5.7\%) \\
\bottomrule
\end{tabular}
\end{minipage}\hspace{0.012\textwidth}
\begin{minipage}[t]{0.28\textwidth}
\centering
\scriptsize
\caption{HighSchoolBench length and complexity statistics.}
\label{tab:hsb_complexity}
\begin{tabular}{@{}lr@{}}
\toprule
\rowcolor{blue!10}Statistic & Value \\
\midrule
\rowcolor{red!5}\multicolumn{2}{@{}l@{}}{\textit{Words: mean / median / 95th / max}} \\
Question words & 22.0 / 17.0 / 55.0 / 215.0 \\
Context words & 49.5 / 25.0 / 181.0 / 1,581.0 \\
MCQ choice words & 25.3 / 16.0 / 74.0 / 222.0 \\
Full-input words & 89.7 / 68.0 / 230.0 / 1,629.0 \\
\midrule
\rowcolor{red!5}\multicolumn{2}{@{}l@{}}{\textit{MCQ structure}} \\
Candidate choices & 4.4 / 4.0 / 5.0 / 14.0 \\
Exactly 4 choices & 4,423 (64.1\%) \\
Fewer / more than 4 & 107 (1.5\%) / 2,374 (34.4\%) \\
Multiple-correct MCQs & 264 (3.8\%) \\
\midrule
\rowcolor{red!5}\multicolumn{2}{@{}l@{}}{\textit{OEQ answers}} \\
Answer words & 52.3 / 34.0 / 161.0 / 1,009.0 \\
Calculation w/ work & 949 (32.1\%); 93.5 mean \\
Explanation & 1,181 (40.0\%); 45.2 mean \\
Multi-part answer & 86 (2.9\%); 65.5 mean \\
Numerical answer & 243 (8.2\%); 2.2 mean \\
\bottomrule
\end{tabular}
\vspace{1pt}
\begin{tabular}{@{}lrlr@{}}
\toprule
\rowcolor{blue!10}\multicolumn{4}{@{}l@{}}{\phantom{Subject distribution}} \\
\midrule
Hist. & 494 (5.0\%) & Environ. Sci. & 136 (1.4\%) \\
Geog. & 131 (1.3\%) & Econ. & 119 (1.2\%) \\
Civics & 83 (0.8\%) &  &  \\
\bottomrule
\end{tabular}
\end{minipage}\hspace{0.012\textwidth}
\begin{minipage}[t]{0.43\textwidth}
\centering
\tiny
\caption{Assessments ranked by average input words (full forms below).}
\label{tab:hsb_assessment_complexity}
\begin{tabular}{@{}lrrrlrrr@{}}
\toprule
\rowcolor{blue!10}Nat./intl./comp. & MCQ\% & OEQ\% & Avg. & State & MCQ\% & OEQ\% & Avg. \\
\midrule
1. AP & 0.0 & 33.0 & 160.5 & 1. Regents & 0.5 & 0.8 & 176.1 \\
2. PISA & 0.1 & 0.4 & 139.1 & 2. MCAP & 1.5 & 0.6 & 100.1 \\
3. USAPhO & 5.1 & 11.7 & 108.9 & 3. M-STEP & 0.3 & 0.0 & 91.5 \\
4. USAAAO & 4.8 & 7.6 & 107.8 & 4. FL EOC & 0.3 & 0.0 & 89.7 \\
5. USESO & 8.4 & 8.4 & 85.7 & 5. MCAS & 7.0 & 0.0 & 89.0 \\
6. USABO & 12.7 & 0.0 & 72.6 & 6. DC CAPE & 0.9 & 1.8 & 87.8 \\
7. PhysBowl & 9.1 & 0.0 & 68.4 & 7. MO EOC & 2.0 & 0.8 & 81.3 \\
8. IB & 2.6 & 10.5 & 64.0 & 8. Keystone & 6.2 & 6.2 & 80.5 \\
9. NAEP & 1.3 & 0.5 & 63.1 & 9. NC EOC & 1.0 & 0.5 & 72.5 \\
10. USNCO & 19.5 & 13.0 & 55.9 & 10. STAAR & 9.9 & 0.4 & 65.8 \\
11. SAT & 3.0 & 2.2 & 48.4 & 11. GA Miles. & 1.8 & 0.3 & 58.9 \\
12. PSAT & 1.1 & 0.9 & 46.5 & 12. VA SOL & 1.0 & 0.2 & 35.3 \\
\bottomrule
\end{tabular}
\vspace{2pt}\hspace{0.015\linewidth}\parbox{0.965\linewidth}{\raggedright\tiny \emph{Table~\ref{tab:hsb_assessment_complexity} note:} Avg. input is the mean number of input words for that assessment (context, question, and MCQ answer choices when applicable). MCQ\% and OEQ\% are shares of all MCQs and all OEQs, respectively. Full forms: NAEP = National Assessment of Educational Progress; SAT = SAT; PSAT = Preliminary SAT; PISA = Programme for International Student Assessment; AP = Advanced Placement; IB = International Baccalaureate; PhysicsBowl = PhysicsBowl Contest; USNCO = U.S. National Chemistry Olympiad; USESO = United States Earth Science Organization; USAPhO = United States Physics Olympiad; USAAAO = USA Astronomy and Astrophysics Olympiad; USABO = USA Biology Olympiad; DC CAPE Assessment = District of Columbia Comprehensive Assessments of Progress in Education; Georgia Milestones = Georgia Milestones Assessment System; MCAS = Massachusetts Comprehensive Assessment System; Regents = New York High School Regents Examination; Keystone = Pennsylvania Keystone Exams; Florida EOC = Florida End-of-Course Assessments; MCAP = Maryland Comprehensive Assessment Program; North Carolina EOC = North Carolina End-of-Course Tests; STAAR = State of Texas Assessments of Academic Readiness; M-STEP = Michigan Student Test of Educational Progress; Missouri EOC = Missouri End-of-Course Assessments; Virginia SOL = Virginia Standards of Learning.}
\end{minipage}
\end{table*}

\subsection{HighSchoolBench Dataset Statistics}

Following application of this framework, Tables~\ref{tab:hsb_composition}--\ref{tab:hsb_assessment_complexity} provide a more detailed view of the benchmark's composition and complexity. Algebra and Mechanics account for 55.0\% and 50.8\% of Mathematics and Physics, respectively, while U.S. History comprises 78.3\% of History; Chemistry is more broadly distributed across 17 domains. Source complexity also varies: Regents has the longest average input (176.1 words), followed by AP (160.5), while OEQs are dominated by explanations (40.0\%) and worked calculations (32.1\%). These patterns identify structurally demanding sources and answer forms; empirical difficulty is examined in the results.

\section{Benchmarking Experiments}

Our second contribution is a systematic evaluation of 22 language and vision-language models across model scale, tuning strategy, and zero- and few-shot settings. We examine overall MCQ and OEQ performance, as well as variation by input modality, OEQ answer form, and domain.

\noindent{\textbf{Models tested.}} We evaluated two model categories: instruction-tuned (\textit{IT}) and reasoning (\textit{R}) models. Models with up to 15B parameters were categorized as small, those with more than 15B and up to 70B as mid-sized, and those with more than 70B as large.
From Mistral AI, we evaluated the multimodal Ministral-3 \cite{liu2026ministral} variants (3B, 8B, and 14B) in both \textit{IT} and \textit{R} modes, yielding six models. We also included the multimodal Mistral-Medium-3.5-128B (\textit{IT}), resulting in seven Mistral models. From Alibaba Cloud, we evaluated the multimodal Qwen3.5 \cite{qwen3.5} variants (0.8B, 2B, and 9B) in \textit{IT} mode. We additionally tested two 30B Qwen3 \textit{IT} models: the text-only Qwen3-30B-A3B-Instruct and the multimodal Qwen3-Omni-30B-A3B-Instruct \cite{xu2025qwen3-omni}. The \textit{R} models comprised Qwen3.5 variants with 122B and 397B parameters and Qwen3.6 variants with 27B \cite{qwen3.6-27b} and 35B \cite{qwen36_35b_a3b} parameters, all supporting text and image inputs. The remaining \textit{IT} models were the text-only NVIDIA Nemotron-3-Nano (4B) and Swiss AI Apertus-70B \cite{swissai2025apertus}, together with the multimodal Google Gemma-4 (31B) \cite{gemmateam2026gemma4}. We also evaluated three text-only \textit{R} models: DeepSeek-V4-Flash (158B) \cite{deepseekai2026deepseekv4}, OpenAI GPT-OSS (120B) \cite{agarwal2025gpt}, and zai-org GLM-4.7 (358B) \cite{zeng2025glm}. In total, we evaluated 22 models: 12 \textit{IT} and 10 \textit{R} models. Small models were evaluated in-house on NVIDIA RTX 2080 Ti, L40S, or H100 GPUs, subject to availability; medium and large models used the Chat AI API \cite{doosthosseini2026saia} or OpenRouter.

\noindent{\textbf{Evaluation settings and metrics.}}
We evaluate all models in zero-shot and few-shot (i.e., 3-shot) settings, with demonstrations drawn dynamically from the training split. Because HighSchoolBench is intended primarily for benchmarking, approximately 80\% of each question type is reserved for testing: MCQs are split into 5,519 test (79.94\%), 1,050 train (15.21\%), and 335 validation (4.97\%) questions, while OEQs comprise 2,362 test (80.01\%), 449 train (15.21\%), and 141 validation (4.78\%) questions. For each 3-shot query, examples are selected from the same domain and subdomain where possible, otherwise from the same domain, while matching the question type, context configuration, and answer type. We do not add explicit chain-of-thought instructions, but evaluate models under their native generation behavior to maintain a uniform prompting protocol across IT and R models. MCQs are evaluated using exact-match accuracy, whereas OEQs use answer-form-specific metrics: final-answer match, equation validity, and ROUGE-L for worked solutions; ROUGE-L and METEOR \cite{banerjee2005meteor} for descriptions; component correctness, ROUGE-L, and METEOR for multi-part responses; and normalized exact match for exact/short answers. For each OEQ, all applicable metric scores are averaged, and the overall OEQ score is the mean of these per-question averages.

\subsection{Results and Discussion}

HighSchoolBench is designed to assess whether current models perform reliably on the knowledge and task formats expected at Grades~9--12. We organize the results around three research questions (\textbf{RQs}) examining overall performance, modality and answer-forms, and domain difficulty.

\begin{table}[!tb]
\centering
\small
\setlength{\tabcolsep}{2.5pt}
\renewcommand{\arraystretch}{0.92}
\begin{tabular}{@{}lccc@{}}
\toprule
Model & Type & MCQ & OEQ \\
\midrule

\multicolumn{4}{@{}l}{\textbf{Full multimodal benchmark}} \\

\multicolumn{4}{@{}l}{\textit{Alibaba Cloud}} \\
Qwen3.5-0.8B   & IT-S & \inc{35.7}{40.4}{4.8} & \dec{13.0}{12.6}{0.4} \\
Qwen3.5-2B     & IT-S & \inc{47.0}{50.6}{3.6} & \inc{14.4}{14.5}{0.1} \\
Qwen3.5-9B     & IT-S & \inc{63.4}{66.5}{3.1} & \inc{17.6}{18.5}{0.8} \\
Qwen3-Omni-30B & IT-M & \inc{68.8}{70.3}{1.5} & \inc{18.3}{19.4}{1.1} \\
Qwen3.6-27B    & R-M  & \high{\inc{88.9}{89.2}{0.3}} & \inc{22.1}{23.4}{1.3} \\
Qwen3.6-35B    & R-M  & \high{\dec{89.0}{88.9}{0.2}} & \inc{22.1}{23.2}{1.1} \\
Qwen3.5-122B   & R-L  & \vhigh{\inc{88.2}{91.0}{2.7}} & \inc{21.8}{22.2}{0.4} \\
Qwen3.5-397B   & R-L  & \vhigh{\inc{88.5}{91.7}{3.2}} & \dec{22.3}{22.1}{0.2} \\

\multicolumn{4}{@{}l}{\textit{Mistral AI}} \\
Mistral-3.5-128B & IT-L & \inc{69.5}{71.6}{2.1} & \inc{17.4}{17.8}{0.4} \\
Ministral-3B     & IT-S & \inc{41.6}{48.9}{7.4} & \dec{14.6}{14.2}{0.4} \\
Ministral-8B     & IT-S & \inc{56.3}{59.8}{3.6} & \inc{16.9}{17.1}{0.2} \\
Ministral-14B    & IT-S & \inc{60.1}{64.1}{4.0} & \dec{17.4}{17.2}{0.1} \\
Ministral-3B     & R-S  & \inc{35.2}{49.2}{14.0} & \inc{14.9}{15.0}{0.2} \\
Ministral-8B     & R-S  & \inc{55.1}{57.3}{2.2} & \inc{16.3}{16.8}{0.5} \\
Ministral-14B    & R-S  & \inc{59.9}{63.0}{3.1} & \inc{16.0}{16.6}{0.6} \\

\multicolumn{4}{@{}l}{\textit{Google}} \\
Gemma-31B & IT-M & \dec{74.5}{70.9}{3.6} & \inc{19.0}{20.7}{1.7} \\

\midrule
\multicolumn{4}{@{}l}{\textbf{Text-only subset}} \\

\multicolumn{4}{@{}l}{\textit{NVIDIA}} \\
Nemotron-4B & IT-S & \inc{51.5}{55.1}{3.6} & \inc{13.7}{14.4}{0.7} \\

\multicolumn{4}{@{}l}{\textit{Alibaba Cloud}} \\
Qwen3-30B & IT-M & \inc{72.0}{74.1}{2.2} & \inc{18.7}{19.3}{0.6} \\

\multicolumn{4}{@{}l}{\textit{Swiss AI}} \\
Apertus-70B & IT-L & \inc{45.3}{49.3}{4.0} & \inc{12.3}{12.7}{0.5} \\

\multicolumn{4}{@{}l}{\textit{OpenAI}} \\
GPT-OSS-120B & R-L & \high{\inc{87.4}{89.7}{2.4}} & \inc{20.1}{20.5}{0.5} \\

\multicolumn{4}{@{}l}{\textit{DeepSeek}} \\
DeepSeek-V4 & R-L & \high{\inc{83.7}{87.8}{4.2}} & \inc{21.1}{22.4}{1.3} \\

\multicolumn{4}{@{}l}{\textit{Z.ai}} \\
GLM-4.7 & R-L & \high{\inc{76.0}{77.7}{1.8}} & \inc{19.2}{21.0}{1.8} \\

\bottomrule
\end{tabular}
\caption{Overall MCQ exact-match accuracy and OEQ overall scores.
Each cell reports zero-shot/bold few-shot performance (\%) and
the few-shot change in percentage points; arrows indicate
improvement or degradation. Light/dark blue marks MCQ few-shot
scores of 75--89.9\%/$\geq$90\%. Full multimodal and text-only
models are evaluated on their respective benchmark subsets.
IT/R denote instruction-tuned/reasoning models; S/M/L denote
model size.}
\label{tab:overall-results}
\end{table}

\noindent\textbf{RQ1: How do model scale, tuning strategy, and few-shot prompting affect overall performance?}
As shown in Table~\ref{tab:overall-results}, reasoning models dominate overall MCQ performance, with Qwen3.5-397B reaching 91.7\%, whereas the strongest multimodal IT model, Mistral-3.5-128B, reaches 71.6\%. By contrast, OEQ performance peaks at only 23.4\%, showing that high MCQ accuracy does not imply reliable constructed responses. The clearest few-shot gain occurs for Ministral-3B R, whose MCQ accuracy increases by 14.0 points.  For OEQs, no model gains more than 1.8 points, and several models decline. Among small models, Qwen3.5-9B is the most promising, reaching 66.5\% on MCQs and 18.5\% on OEQs. The matched Ministral variants show no consistent R advantage: IT performs better at 8B and 14B, while the 3B variants are effectively tied. Qwen3.5-0.8B and Apertus-70B are the weakest models on the multimodal and text-only subsets, respectively. Within matched families, larger variants generally perform better, especially on MCQs; however, the 27B--35B Qwen R models rival the 122B--397B variants, so gains are not monotonic with scale.

\begin{table}[!htb]
\centering
\scriptsize
\setlength{\tabcolsep}{0.7pt}
\renewcommand{\arraystretch}{0.90}
\begin{tabular}{@{}lcccc@{}}
\toprule
\textbf{Model} & \textbf{Type} &
\textbf{Text} & \textbf{Table} & \textbf{Image} \\
\midrule

\multicolumn{5}{@{}l}{\textbf{Full multimodal benchmark}} \\

\multicolumn{5}{@{}l}{\textit{Alibaba Cloud}} \\
Qwen3.5-0.8B
  & IT-S
  & \inc{39}{47}{7}
  & \dec{25}{17}{8}
  & \inc{30}{36}{6} \\
Qwen3.5-2B
  & IT-S
  & \inc{53}{56}{3}
  & \inc{38}{42}{4}
  & \inc{42}{47}{5} \\
Qwen3.5-9B
  & IT-S
  & \inc{70}{72}{3}
  & \high{\inc{71}{79}{8}}
  & \inc{51}{55}{5} \\
Qwen3-Omni-30B
  & IT-M
  & \high{\inc{75}{76}{1}}
  & \vhigh{\same{92}{92}}
  & \inc{52}{57}{5} \\
Qwen3.6-27B
  & R-M
  & \vhigh{\same{91}{91}}
  & \vhigh{\same{100}{100}}
  & \high{\dec{77}{76}{2}} \\
Qwen3.6-35B
  & R-M
  & \high{\dec{91}{89}{1}}
  & \vhigh{\same{100}{100}}
  & \high{\inc{76}{78}{2}} \\
Qwen3.5-122B
  & R-L
  & \vhigh{\inc{90}{92}{3}}
  & \vhigh{\same{100}{100}}
  & \high{\inc{80}{81}{1}} \\
Qwen3.5-397B
  & R-L
  & \vhigh{\inc{90}{93}{3}}
  & \vhigh{\same{100}{100}}
  & \high{\inc{84}{85}{2}} \\

\multicolumn{5}{@{}l}{\textit{Mistral AI}} \\
Ministral-3B
  & IT-S
  & \inc{51}{58}{7}
  & \same{33}{33}
  & \inc{41}{42}{2} \\
Ministral-8B
  & IT-S
  & \inc{62}{68}{5}
  & \inc{46}{67}{21}
  & \inc{36}{49}{13} \\
Ministral-14B
  & IT-S
  & \inc{67}{71}{5}
  & \inc{54}{67}{13}
  & \inc{47}{51}{4} \\
Mistral-3.5-128B
  & IT-L
  & \high{\inc{76}{78}{2}}
  & \high{\same{88}{88}}
  & \inc{49}{54}{4} \\
Ministral-3B
  & R-S
  & \inc{44}{56}{11}
  & \same{25}{25}
  & \inc{29}{34}{5} \\
Ministral-8B
  & R-S
  & \inc{62}{65}{3}
  & \inc{58}{63}{4}
  & \inc{47}{49}{2} \\
Ministral-14B
  & R-S
  & \inc{67}{70}{3}
  & \inc{54}{67}{13}
  & \inc{51}{54}{3} \\

\multicolumn{5}{@{}l}{\textit{Google}} \\
Gemma-31B
  & IT-M
  & \high{\dec{79}{75}{5}}
  & \high{\same{83}{83}}
  & \inc{57}{68}{10} \\

\midrule
\multicolumn{5}{@{}l}{\textbf{Text-only subset}} \\

\multicolumn{5}{@{}l}{\textit{NVIDIA}} \\
Nemotron-4B
  & IT-S
  & \inc{55}{59}{4}
  & \inc{42}{67}{25}
  & \na \\

\multicolumn{5}{@{}l}{\textit{Alibaba Cloud}} \\
Qwen3-30B
  & IT-M
  & \high{\inc{76}{78}{2}}
  & \vhigh{\same{96}{96}}
  & \na \\

\multicolumn{5}{@{}l}{\textit{Swiss AI}} \\
Apertus-70B
  & IT-L
  & \inc{54}{56}{2}
  & \inc{33}{54}{21}
  & \na \\

\multicolumn{5}{@{}l}{\textit{OpenAI}} \\
GPT-OSS-120B
  & R-L
  & \vhigh{\inc{89}{91}{2}}
  & \vhigh{\same{100}{100}}
  & \na \\

\multicolumn{5}{@{}l}{\textit{DeepSeek}} \\
DeepSeek-V4
  & R-L
  & \high{\inc{85}{89}{3}}
  & \high{\dec{100}{88}{13}}
  & \na \\

\multicolumn{5}{@{}l}{\textit{Z.ai}} \\
GLM-4.7
  & R-L
  & \high{\inc{79}{81}{1}}
  & \vhigh{\inc{88}{96}{8}}
  & \na \\

\bottomrule
\end{tabular}

\caption{MCQ exact-match performance by answer-option
modality, macro-averaged across available domains.
Each cell reports zero-shot/bold few-shot accuracy
(\%); arrows indicate improvement or degradation
in percentage points, calculated before rounding.
Light/dark blue marks rounded few-shot scores of
75--89\%/$\geq$90\%. Text-only models use a separate
subset and have no image results.
}
\label{tab:mcq-input-modality}
\end{table}

\begin{table}[!htb]
\centering
\scriptsize
\setlength{\tabcolsep}{0.7pt}
\renewcommand{\arraystretch}{0.90}
\begin{tabular}{@{}lccccc@{}}
\toprule
\textbf{Model} & \textbf{Type} &
\textbf{Worked} & \textbf{Description} &
\textbf{Multi-part} & \textbf{Exact/short} \\
\midrule

\multicolumn{6}{@{}l}{\textbf{Full multimodal benchmark}} \\

\multicolumn{6}{@{}l}{\textit{Alibaba Cloud}} \\
Qwen3.5-0.8B
  & IT-S
  & \inc{1}{1}{0.1}
  & \dec{26}{26}{0.5}
  & \dec{26}{21}{4}
  & \dec{6}{5}{2} \\
Qwen3.5-2B
  & IT-S
  & \inc{2}{3}{1}
  & \dec{28}{26}{1}
  & \dec{26}{22}{4}
  & \dec{16}{13}{3} \\
Qwen3.5-9B
  & IT-S
  & \dec{10}{8}{1}
  & \dec{30}{29}{0.9}
  & \dec{29}{29}{0.4}
  & \dec{22}{20}{2} \\
Qwen3-Omni-30B
  & IT-M
  & \inc{9}{10}{0.7}
  & \dec{28}{28}{0.6}
  & \dec{33}{27}{6}
  & \inc{17}{21}{3} \\
Qwen3.6-27B
  & R-M
  & \inc{18}{20}{2}
  & \inc{29}{29}{0.3}
  & \inc{27}{32}{5}
  & \inc{29}{31}{2} \\
Qwen3.6-35B
  & R-M
  & \inc{21}{22}{1}
  & \dec{28}{27}{0.7}
  & \dec{33}{30}{3}
  & \inc{28}{30}{2} \\
Qwen3.5-122B
  & R-L
  & \inc{19}{21}{2}
  & \dec{30}{30}{0.6}
  & \dec{30}{29}{0.1}
  & \dec{28}{23}{5} \\
Qwen3.5-397B
  & R-L
  & \inc{19}{23}{4}
  & \dec{31}{28}{3}
  & \inc{26}{34}{8}
  & \dec{28}{26}{2} \\

\multicolumn{6}{@{}l}{\textit{Mistral AI}} \\
Ministral-3B
  & IT-S
  & \inc{3}{4}{0.7}
  & \dec{27}{24}{3}
  & \inc{24}{26}{2}
  & \dec{13}{11}{2} \\
Ministral-8B
  & IT-S
  & \inc{7}{7}{0.6}
  & \dec{28}{27}{1}
  & \inc{31}{31}{0.2}
  & \inc{14}{18}{3} \\
Ministral-14B
  & IT-S
  & \dec{7}{6}{0.3}
  & \dec{28}{26}{3}
  & \dec{28}{27}{0.6}
  & \dec{20}{19}{0.7} \\
Mistral-3.5-128B
  & IT-L
  & \dec{15}{12}{4}
  & \dec{26}{24}{2}
  & \inc{22}{27}{4}
  & \inc{22}{23}{0.6} \\
Ministral-3B
  & R-S
  & \inc{3}{4}{2}
  & \dec{28}{26}{2}
  & \dec{28}{21}{8}
  & \inc{9}{15}{6} \\
Ministral-8B
  & R-S
  & \inc{5}{6}{0.1}
  & \dec{29}{28}{1}
  & \dec{32}{31}{0.5}
  & \inc{13}{18}{5} \\
Ministral-14B
  & R-S
  & \inc{5}{7}{2}
  & \dec{27}{26}{1}
  & \dec{28}{25}{3}
  & \inc{18}{20}{2} \\

\multicolumn{6}{@{}l}{\textit{Google}} \\
Gemma-31B
  & IT-M
  & \inc{12}{13}{0.9}
  & \inc{29}{31}{3}
  & \dec{29}{25}{3}
  & \inc{24}{26}{2} \\

\midrule
\multicolumn{6}{@{}l}{\textbf{Text-only subset}} \\

\multicolumn{6}{@{}l}{\textit{NVIDIA}} \\
Nemotron-4B
  & IT-S
  & \inc{2}{2}{0.6}
  & \dec{27}{25}{2}
  & \inc{27}{31}{4}
  & \inc{8}{10}{2} \\

\multicolumn{6}{@{}l}{\textit{Alibaba Cloud}} \\
Qwen3-30B
  & IT-M
  & \inc{13}{14}{0.9}
  & \dec{28}{28}{0.4}
  & \dec{36}{27}{8}
  & \dec{24}{22}{2} \\

\multicolumn{6}{@{}l}{\textit{Swiss AI}} \\
Apertus-70B
  & IT-L
  & \dec{3}{3}{0.6}
  & \dec{25}{24}{0.3}
  & \dec{24}{15}{9}
  & \inc{15}{17}{2} \\

\multicolumn{6}{@{}l}{\textit{OpenAI}} \\
GPT-OSS-120B
  & R-L
  & \dec{16}{14}{3}
  & \inc{26}{26}{0.4}
  & \dec{30}{24}{6}
  & \inc{21}{24}{3} \\

\multicolumn{6}{@{}l}{\textit{DeepSeek}} \\
DeepSeek-V4
  & R-L
  & \dec{20}{19}{1}
  & \dec{30}{28}{2}
  & \dec{34}{24}{10}
  & \inc{24}{24}{0.2} \\

\multicolumn{6}{@{}l}{\textit{Z.ai}} \\
GLM-4.7
  & R-L
  & \inc{17}{18}{1}
  & \dec{30}{29}{0.5}
  & \dec{34}{22}{12}
  & \inc{23}{24}{1} \\

\bottomrule
\end{tabular}

\caption{OEQ performance by answer form, macro-averaged across available domains. Cells report zero-shot/bold few-shot scores (\%); arrows indicate improvement or degradation. Worked, description, multi-part, and exact/short responses use final-answer match, METEOR, component correctness, and normalized exact match, respectively. 
}
\label{tab:oeq-answer-form}
\end{table}

\noindent\textbf{RQ2: Which modalities and OEQ forms are most challenging?}
As shown in Table~\ref{tab:mcq-input-modality}, image-based MCQs are the clearest multimodal bottleneck. The strongest R models achieve 89--93\% on text and 100\% on tables, but only 76--85\% on images. 
This suggests that heterogeneous image-based evidence, rather than multimodality itself, is the main bottleneck.
The same pattern holds for IT models: Mistral-3.5-128B reaches 78\% on text and 88\% on tables, but only 54\% on images. Among small models, Qwen3.5-9B is strongest across all three modalities, whereas Ministral-3B R is a notable exception, trailing its text score by 31 points on tables and 22 points on images. Table~\ref{tab:oeq-answer-form} shows that no OEQ form is solved reliably. Since the answer forms use different metrics, their absolute scores are not directly comparable; nevertheless, worked solutions remain especially weak, indicating difficulty in producing complete derivations rather than merely selecting an answer. Few-shot prompting is also unstable for multi-part responses, with gains for Qwen3.5-397B but large declines for GLM-4.7 and DeepSeek-V4. By contrast, exact/short responses improve more consistently for R models, suggesting that demonstrations help answer calibration more readily than extended structured reasoning.

\begin{figure}[!htb]
\centering
\includegraphics[width=\columnwidth]{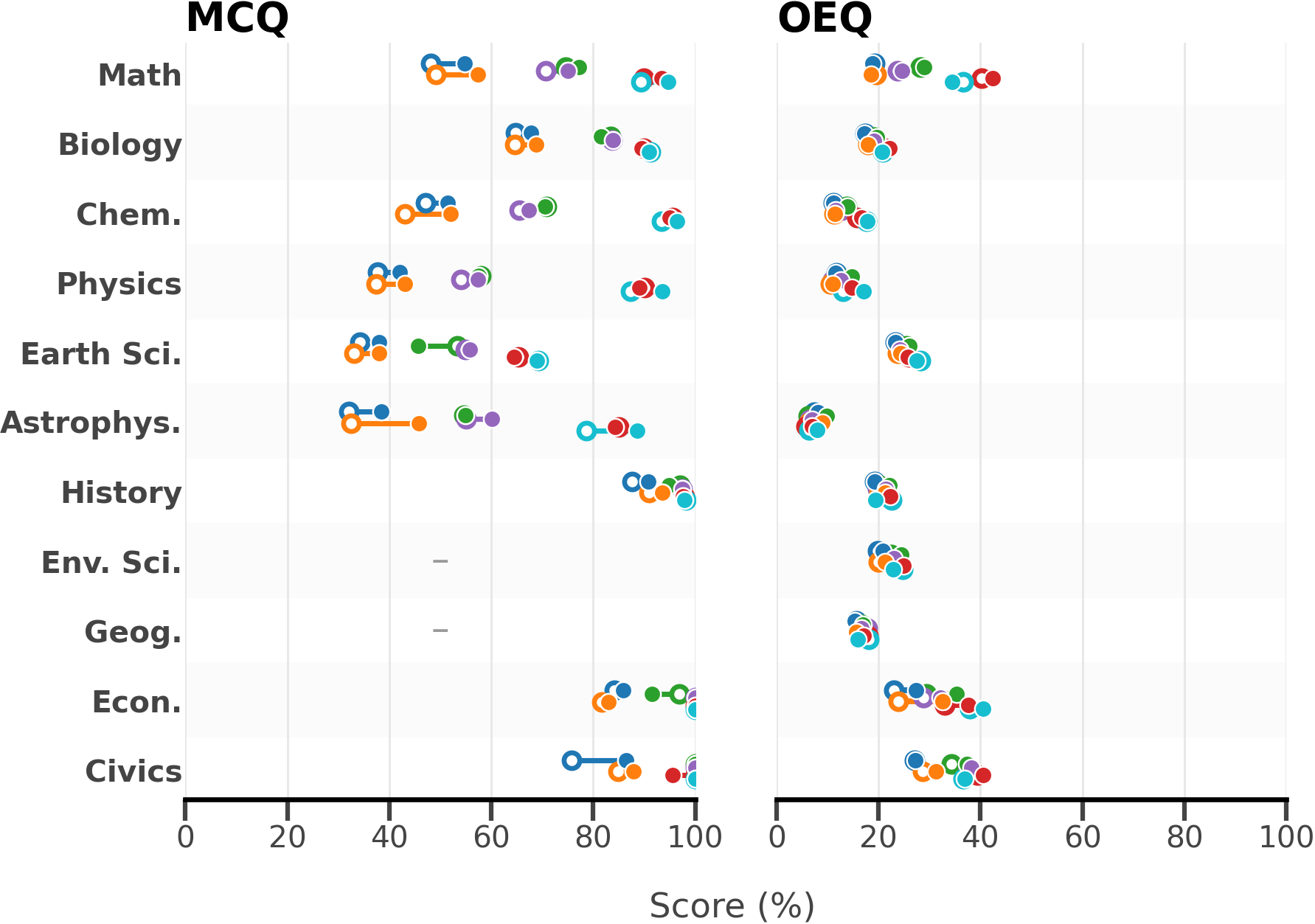}
\caption{Domain-wise MCQ and OEQ scores on the full multimodal benchmark, macro-averaged over available models in each tuning--size group. \textcolor{itsblue}{IT-S}/\textcolor{itmgreen}{IT-M}/\textcolor{itlpurple}{IT-L} and \textcolor{rsorange}{R-S}/\textcolor{rmred}{R-M}/\textcolor{rlcyan}{R-L} denote the groups. Hollow/filled markers show zero-/few-shot scores, connecting lines show their change, and dashes indicate unavailable domains.}
\label{fig:domain-group-performance}
\end{figure}

\noindent\textbf{RQ3: Which domains remain hardest across model families and scales?}
Figure~\ref{fig:domain-group-performance} reports each tuning--size group's domain score; the line connecting each hollow zero-shot marker to its filled few-shot marker shows the direction and magnitude of the few-shot change. MCQ scores are highest and most tightly clustered for history, economics, and civics, generally around 80--100\%, whereas mathematics, chemistry, physics, earth science, and astrophysics span much wider ranges, revealing greater dependence on model family and scale. OEQ scores remain below roughly 40\% in every domain, with astrophysics near the bottom and chemistry and physics also consistently weak. The close overlap of most hollow and filled markers indicates that these domain gaps are driven more by underlying model capability than by few-shot prompting.

\section{Conclusion and Future Work}

We introduced HighSchoolBench and, to our knowledge, the first systematic evaluation of state-of-the-art language and vision-language models on authentic Grades~9--12, science-dominant assessments. Across 22 diverse models, including compact variants relevant to educational applications, reasoning models lead on MCQs, while OEQs, image-based questions, and worked solutions remain challenging and few-shot gains are inconsistent.

Our reproducible framework shows how modern OCR, source-specific preprocessing, schema-constrained IE, and validation can support high-quality benchmark curation from heterogeneous examination documents. We exclude 95 OEQs requiring visual responses: 26 with text-only and 69 with text-and-image context. Evaluating generated diagrams and other visual answers requires dedicated protocols, such as GenExam \cite{wang2025genexam}, and remains future work. 

\bibliography{aaai2027}


\end{document}